\documentclass[11pt]{article}
\usepackage[margin=1in]{geometry}
\usepackage[utf8]{inputenc}
\usepackage[T1]{fontenc}
\usepackage{lmodern}
\usepackage{microtype}
\usepackage{booktabs}
\usepackage{multirow}
\usepackage{graphicx}
\usepackage{amsmath,amssymb,bm,mathtools}
\usepackage{xcolor}
\usepackage[font=small,labelfont=bf]{caption}
\usepackage[numbers,sort&compress]{natbib}
\PassOptionsToPackage{hyphens}{url}
\usepackage[colorlinks=true,linkcolor=blue!60!black,citecolor=blue!60!black,urlcolor=blue!60!black]{hyperref}

\newcommand{\dz}{\textsc{DoZero}}
\DeclareMathOperator*{\topk}{TopK}
\DeclareMathOperator{\softmax}{softmax}
\DeclareMathOperator{\KL}{KL}
\DeclareMathOperator{\LN}{LN}
\DeclareMathOperator{\GELU}{GELU}
\definecolor{dzblue}{HTML}{2A78D6}
\definecolor{dzorange}{HTML}{EB6834}
\definecolor{dzaqua}{HTML}{1BAF7A}
\definecolor{dzink}{HTML}{52514E}

\title{\dz: Tiny Portuguese Embedding Models Trained from Scratch}
\author{Tardelli Ronan Coelho Stekel\\
Federal Institute of S\~ao Paulo (IFSP), Brazil\\
\texttt{stekel@ifsp.edu.br}}
\date{}

\begin{document}
\maketitle

\begin{abstract}
We present \dz, a family of Brazilian-Portuguese text-embedding models with 1.5M, 7.5M and 37.5M parameters, trained from random initialization.
Each model is a single mixture-of-experts encoder with two output views: a mean-pooled single vector for classification, clustering and similarity, and 128-dimensional per-token vectors scored with MaxSim (late interaction) for search.
Training has two stages.
The first distills Qwen3-Embedding-8B into the single vector on 800k decontaminated Portuguese texts.
The second trains both views jointly on up to 690k synthetic query--passage pairs written by an LLM and filtered by a teacher round trip, with mined hard negatives and knowledge distillation from a ColBERT teacher.
On MTEB-BR, a benchmark of native Brazilian-Portuguese tasks, the 1.5M and 7.5M models reach 48.6 and 50.0 macro when the eight search tasks are routed to the MaxSim view (46.0 and 48.7 with the single vector alone).
No model below 97M parameters on the MTEB-BR leaderboard scores higher.
On four CPU cores the two models encode 390 and 80 passages per second, 18 and 3.7 times as many as multilingual-e5-small.
In our ablations, a pretrained initialization brought no gain for the single vector, more synthetic data mattered more than the choice among ColBERT teachers, and a much larger teacher hurt a very small student.
Scaling the student to 37.5M parameters adds only +1.1 macro.
A comparison with the teachers suggests why: in search the students reach 91--97\% of their ColBERT teachers, but they recover only 67--78\% of the large teacher's pair-classification and STS quality, which points to the supervision signal rather than model capacity as the limiting factor.
Models, code, training data and teacher vectors are released under permissive licenses.
\end{abstract}

\section{Introduction}

Text embeddings are the default building block for semantic search, retrieval-augmented generation (RAG), clustering and deduplication.
The best embedding models today are large: on MTEB-BR~\citep{stekel-2026-mtebbr}, the strongest open models have billions of parameters~\citep{qwen3-team-2024-qwen3}.
Many deployments, however, run on CPUs or small devices, or must index corpora so large that encoding cost dominates.
For Portuguese, the small end of the spectrum is served mostly by multilingual models and by static (lookup-table) embeddings~\citep{tulkens-vandongen-2024-model2vec}.

This paper asks how far a \emph{very} small Portuguese encoder can go when it is trained from random weights with modern distillation and synthetic data, on a single GPU.
We introduce \dz, a family of models with 1.5M, 7.5M and 37.5M parameters built on a ModernBERT-style encoder~\citep{warner-etal-2024-modernbert} with a mixture-of-experts feed-forward layer and a factorized input embedding.
No pretrained weights are used for the students.

\begin{figure}[t]
\centering
\includegraphics[width=\linewidth,page=1]{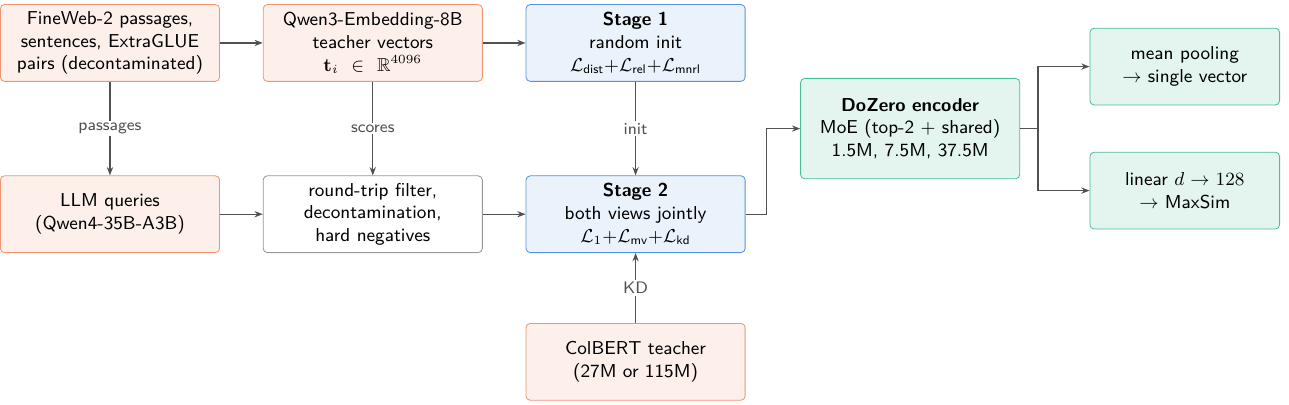}
\caption{\dz{} training pipeline. Orange: data and teachers; blue: training stages; green: the released model and its two views. Stage~1 distills the teacher vectors into the single vector; stage~2 adds the MaxSim view, trained on synthetic queries with mined hard negatives and KD from a ColBERT teacher.}
\label{fig:overview}
\end{figure}

The same backbone serves two views: a mean-pooled single vector and a late-interaction (MaxSim) view~\citep{khattab-zaharia-2020-colbert}.
A deployment can therefore index once for search and reuse the pooled vector for classification, clustering or similarity.
We train both views jointly; in early experiments, training the single vector alone degraded an existing search view.
Figure~\ref{fig:overview} summarizes the training pipeline: distillation from Qwen3-Embedding-8B, Portuguese queries generated by an LLM with round-trip filtering and hard-negative mining, and knowledge distillation (KD) from a ColBERT teacher, with all training data decontaminated against every MTEB-BR source.

Our results show that 1.5M--7.5M parameters are enough to reach 48.6--50.0 on MTEB-BR (Figure~\ref{fig:pareto}), at a CPU throughput well above that of comparable encoders (Figure~\ref{fig:speed}).
Our ablations add three observations.
For the single vector, a pretrained initialization brought no measurable gain over random weights.
More synthetic training data mattered more than the choice among ColBERT teachers.
In one experiment, a teacher far larger than the student made it worse.
Five times more parameters buy only +1.1 macro, and comparing each view with the teacher that supervises it locates the bottleneck in the supervision signal, especially for pair classification and STS.
Models with ONNX and GGUF exports, code, the distillation set with teacher vectors, and the synthetic query set are all public~\citep{dozero-2026-code}.

\section{Related Work}

Compact sentence encoders are usually obtained by distilling or fine-tuning small pretrained transformers, as in Sentence-BERT models built on MiniLM~\citep{reimers-gurevych-2019-sbert,wang-etal-2020-minilm}, TinyBERT~\citep{jiao-etal-2020-tinybert}, the small E5, Arctic-Embed and Granite models~\citep{wang-etal-2024-e5,merrick-etal-2024-arctic,ibm-2024-granite}, EmbeddingGemma~\citep{google-2024-embeddinggemma} and F2LLM~\citep{f2llm-2025}.
Multilingual knowledge distillation~\citep{reimers-gurevych-2020-multilingual} transfers a teacher's embedding space to a student, and static embeddings distilled from a sentence encoder, such as Model2Vec and its potion models~\citep{tulkens-vandongen-2024-model2vec}, trade quality for extreme speed.
Mixture-of-experts feed-forward layers have also been used in embedding models~\citep{nussbaum-duderstadt-2025-moe}.
\dz{} differs from all of these in that the student starts from random weights.

ColBERT~\citep{khattab-zaharia-2020-colbert,santhanam-etal-2022-colbertv2} scores a query against a document with the sum of per-query-token maximum similarities (MaxSim), and PyLate~\citep{chaffin-sourty-2025-pylate} provides training and retrieval tooling for such models.
The SauerkrautLM-MoEdernColBERT models~\citep{vago-2025-moedernbert} introduced small mixture-of-experts ColBERT encoders with 1.5M to 115M parameters.
We reuse their architecture code, but not their weights, and use two of them as KD teachers.
Other compact late-interaction models include Jina-ColBERT-v2~\citep{jha-etal-2024-jinacolbert}, and BGE-M3~\citep{chen-etal-2024-bge-m3} serves dense, sparse and multi-vector outputs from one encoder, as \dz{} does with two views.

LLM-generated queries for unlabeled passages, as in InPars~\citep{bonifacio-etal-2022-inpars}, Promptagator~\citep{dai-etal-2023-promptagator} and Gecko~\citep{lee-etal-2024-gecko}, are now a standard way to build retrieval training data.
Mined hard negatives contain unlabeled positives, which RocketQA~\citep{qu-etal-2021-rocketqa} and NV-Retriever~\citep{moreira-etal-2024-nvretriever} filter with a stronger model; our positive-relative threshold follows the latter, and ANCE~\citep{xiong-etal-2021-ance} showed the value of hard negatives for dense retrieval.
Cross-architecture KD from a stronger ranker~\citep{hofstatter-etal-2020-crossarch} and MNRL with in-batch negatives~\citep{henderson-etal-2017-smartreply} are standard training signals, and we use both.
Distillation is known to suffer when the teacher is much larger than the student~\citep{cho-hariharan-2019-efficacy}, which motivates intermediate ``teacher assistants''~\citep{mirzadeh-etal-2020-ta}; we observe a similar effect in one experiment with a very small retriever.

Portuguese encoders include BERTimbau~\citep{souza-etal-2020-bertimbau} and the Serafim sentence encoders~\citep{rodrigues-etal-2025-serafim}.
MTEB~\citep{muennighoff-etal-2023-mteb,enevoldsen-etal-2025-mmteb} standardized embedding evaluation, and MTEB-BR~\citep{stekel-2026-mtebbr}, the benchmark we report on, gathers 21 native Brazilian-Portuguese tasks in seven task types; another Portuguese suite is MTEB-PT~\citep{okamura-etal-2026-mtebpt}.

\section{Models}

All \dz{} models share one design, summarized in Table~\ref{tab:arch}.
The encoder is a pre-norm ModernBERT-style transformer with rotary position embeddings~\citep{su-etal-2021-roformer} and grouped-query attention~\citep{ainslie-etal-2023-gqa}.
The architecture code is MoEdernBERT~\citep{vago-2025-moedernbert} (Apache-2.0); all weights are initialized at random.

\paragraph{Factorized input embedding.}
The tokenizer is a 16k-token Portuguese Unigram model~\citep{kudo-2018-subword} (NFC, lowercased, accents kept).
To keep the embedding table small, each token $w$ has a $k$-dimensional code $\mathbf{c}_w\in\mathbb{R}^{k}$ ($k=32$ or $64$) that a shared matrix $W_e\in\mathbb{R}^{d\times k}$ lifts to the hidden size $d$, a factorized embedding as in ALBERT~\citep{lan-etal-2020-albert} (the MoEdernBERT code calls it a hash embedding, after~\citep{svenstrup-etal-2017-hash}, although no hashing is involved):
\begin{equation}
\mathbf{x}_w = \LN\!\left(W_e\,\mathbf{c}_w\right).
\end{equation}
With $V=16{,}002$ tokens this costs $Vk+dk$ parameters instead of $Vd$; for the 7.5M model, 1.04M instead of 4.10M.

\paragraph{Mixture-of-experts feed-forward.}
Every layer replaces the feed-forward block with $E$ routed experts and one shared expert~\citep{shazeer-etal-2017-moe,fedus-etal-2022-switch,dai-etal-2024-deepseekmoe}, each a gated GELU unit $f(\mathbf{x})=W_{\text{down}}\big(\GELU(W_{\text{gate}}\mathbf{x})\odot W_{\text{up}}\mathbf{x}\big)$.
A router picks the top two experts per token and renormalizes their weights:
\begin{equation}
\mathbf{g}=\softmax(W_r\mathbf{x}),\qquad
\mathcal{T}=\topk_{2}(\mathbf{g}),\qquad
\operatorname{MoE}(\mathbf{x}) = f_{\text{shared}}(\mathbf{x}) + \sum_{e\in\mathcal{T}} \frac{g_e}{\sum_{e'\in\mathcal{T}} g_{e'}}\, f_e(\mathbf{x}).
\end{equation}
Training adds the standard load-balancing and router $z$-losses with weights $5\times10^{-2}$ and $5\times10^{-3}$, which we denote $\mathcal{L}_{\text{aux}}$.
At inference on CPU, calls with at least 384 tokens compute only the two selected experts of each token; shorter calls (such as a single query) and the ONNX export use a dense path that evaluates every expert and weights them by the router.

\begin{table}[t]
\centering
\caption{\dz{} configurations. ``Active'' counts the parameters used per token on the sparse path: embeddings, attention, the shared expert and two routed experts.}
\label{tab:arch}
\resizebox{\linewidth}{!}{%
\begin{tabular}{lrrrrrr}
\toprule
Model & Params & Active & Layers $\times$ hidden & Heads / KV & Routed experts & Code size $k$ \\
\midrule
\dz-1.5M  & 1.50M  & 0.91M & 2 $\times$ 128 & 2 / 1 & 8 $\times$ 128, top-2 & 32 \\
\dz-7.5M  & 7.54M  & 4.01M & 6 $\times$ 256 & 4 / 2 & 8 $\times$ 128, top-2 & 64 \\
\dz-37.5M & 37.59M & 10.71M & 8 $\times$ 400 & 8 / 4 & 16 $\times$ 200, top-2 & 64 \\
\bottomrule
\end{tabular}}
\end{table}

\paragraph{Two views.}
Let $\mathbf{h}_1,\dots,\mathbf{h}_n\in\mathbb{R}^{d}$ be the final hidden states of a text and $m_i\in\{0,1\}$ its attention mask.
The single vector is the normalized mean
\begin{equation}
\mathbf{v} = \frac{\bar{\mathbf{h}}}{\lVert\bar{\mathbf{h}}\rVert},\qquad \bar{\mathbf{h}}=\frac{\sum_i m_i\mathbf{h}_i}{\sum_i m_i},
\end{equation}
and needs no instruction or prefix.
The multi-vector view applies a linear head $W_c\in\mathbb{R}^{128\times d}$ and normalizes each token, $\mathbf{q}_i = W_c\mathbf{h}_i/\lVert W_c\mathbf{h}_i\rVert$.
Following ColBERT, queries receive a \texttt{[Q]} prefix and are expanded to 32 tokens, documents receive \texttt{[D]}, and relevance is
\begin{equation}
s(q,p)=\sum_{i\in q}\ \max_{j\in p}\ \mathbf{q}_i^{\top}\mathbf{p}_j .
\label{eq:maxsim}
\end{equation}

\section{Training Data}

The distillation corpus has 600k Portuguese passages of at most 100 words from FineWeb-2 (\texttt{por\_Latn})~\citep{penedo-etal-2025-fineweb2}, plus 200k short sentences split from those passages and from pairs.
We add 117,495 positive pairs: pairs from ExtraGLUE pt-BR~\citep{osorio-etal-2024-extraglue} (STS-B with score $\geq 4$, MRPC, RTE and QNLI entailment) and 60k FineWeb pseudo-pairs that map a passage's first sentence to the rest of the passage.
Every text is decontaminated against all strings of the 21 MTEB-BR sources with 13-word shingles, and the source domains of the MTEB-BR datasets (for example \texttt{tcu.gov.br}, \texttt{bcb.gov.br}, Wikipedia, SciELO and Stack Overflow in Portuguese) are blocked.
Numbers formatted as Brazilian taxpayer IDs (CPF) were masked in the released copies.

Every passage, sentence and pair side is embedded with Qwen3-Embedding-8B~\citep{qwen3-team-2024-qwen3}, without instruction, at most 256 tokens, L2-normalized and stored in fp16; we write $\mathbf{t}_i\in\mathbb{R}^{4096}$ for the teacher vector of text $i$.
On MTEB-BR this teacher scores 65.1 macro, with 88.7 on pair classification and 80.7 on STS.

Search training data come from synthetic queries.
We select passages from the corpus after a junk pre-filter, with 35\% of each selection targeted at domains such as law, health and finance, and we hold out 3,000 passages as a synthetic dev set (\texttt{dev\_syn}).
An LLM (Qwen4-35B-A3B~\citep{qwen-2026-qwen4}) writes two typed queries per passage, each a question, a situation, a keyword list or a topic.
A query $q$ written for passage $p$ is kept only if it passes validity and type gates, is not close to any MTEB-BR query (exact match, 6-word shingles and cosine similarity), and passes a round-trip check against the teacher,
\begin{equation}
\operatorname{rank}\big(p \mid q;\ \mathcal{C}\big) \le 3,\qquad \text{ranked by } \cos(\mathbf{t}_q,\mathbf{t}_{p'}),\ p'\in\mathcal{C},
\end{equation}
where $\mathcal{C}$ is the full set of 600k passages and $\mathbf{t}_q$ is computed with Qwen3's query instruction.
For each kept query, the teacher's top-64 passages are stored as hard-negative candidates.
A pilot and a main round generated about 576k queries for 302,658 passages and kept 430,892 pairs, which together with the original pairs gives 548,387 pairs for stage 2.
A third round, used only for the 37.5M model, added 259,129 pairs over 155k new passages, for 690,021 synthetic and 807,516 pairs in total; all synthetic rounds are public.

\section{Training}

\subsection{Stage 1: single-vector distillation}

Let $\mathcal{B}$ be a batch of $B$ texts with student vectors $\mathbf{v}_i$ and teacher vectors $\mathbf{t}_i$.
A linear projection $P\in\mathbb{R}^{4096\times d}$, used only during training, maps the student into the teacher's space, and the main loss pulls the two together:
\begin{equation}
\mathcal{L}_{\text{dist}} = \frac{1}{B}\sum_{i} 2\big(1-\cos(P\mathbf{v}_i,\mathbf{t}_i)\big).
\end{equation}
A relational term transfers the teacher's neighbourhood structure rather than only its coordinates.
With in-batch similarity distributions $\pi^{t}_{i}=\softmax_j(\mathbf{t}_i^{\top}\mathbf{t}_j/\tau)$ and $\pi^{s}_{i}=\softmax_j(\mathbf{v}_i^{\top}\mathbf{v}_j/\tau)$,
\begin{equation}
\mathcal{L}_{\text{rel}} = \frac{1}{B}\sum_i \KL\!\big(\pi^{t}_{i}\,\big\Vert\,\pi^{s}_{i}\big),\qquad \tau=0.1 .
\end{equation}
On a batch of positive pairs $(a_i,b_i)$, MNRL~\citep{henderson-etal-2017-smartreply} adds a contrastive signal with scale $\sigma=20$:
\begin{equation}
\mathcal{L}_{\text{mnrl}} = -\frac{1}{B}\sum_i \log \frac{\exp(\sigma\,\mathbf{v}_{a_i}^{\top}\mathbf{v}_{b_i})}{\sum_{j}\exp(\sigma\,\mathbf{v}_{a_i}^{\top}\mathbf{v}_{b_j})}.
\end{equation}
The stage-1 objective is
\begin{equation}
\mathcal{L}_{1} = \mathcal{L}_{\text{dist}} + 4\,\mathcal{L}_{\text{rel}} + 0.3\,\mathcal{L}_{\text{mnrl}} + \mathcal{L}_{\text{aux}} .
\label{eq:stage1}
\end{equation}
As augmentation, 15\% of the inputs are accent-stripped, since Portuguese text on the web often lacks diacritics.
The 1.5M and 7.5M models train for 12 epochs over the 800k texts, with batch size 512, a cosine schedule and learning rate $3\times10^{-4}$ ($10^{-3}$ for the embeddings), and reach 44.6 and 46.8 MTEB-BR macro as single vectors.
The 37.5M model trains for 6 epochs.
Figure~\ref{fig:curves} (left) shows the held-out distillation error during this stage.

\subsection{Stage 2: dual-view training}

Stage 2 starts from the stage-1 checkpoint, adds a randomly initialized head $W_c$, and trains both views jointly.
For query $q_i$ with positive $p_i^{+}$, the candidate set $\mathcal{C}_i$ contains the positives of the other queries in the batch (128 queries) and two mined hard negatives per query, drawn from different teacher rank bands (2--10, 11--30 and 31--64), so that each query sees both near and far negatives.
Mined negatives often contain unlabeled positives, so we mask every candidate that the teacher scores almost as high as the positive, and every passage within three lines of the positive in the corpus file, which approximates the same source document:
\begin{equation}
\mathcal{M}_i = \big\{\,c\in\mathcal{C}_i : \cos(\mathbf{t}_{q_i},\mathbf{t}_{c}) \ge 0.95\cos(\mathbf{t}_{q_i},\mathbf{t}_{p_i^{+}})\,\big\}\ \cup\ \operatorname{doc}(p_i^{+}).
\end{equation}
For the 1.5M model, the teacher-score part of this mask was inactive for the in-batch candidates of the main query round, whose teacher vectors were missing; the masks on mined negatives were unaffected.
The search loss is MNRL on the MaxSim scores of Eq.~\eqref{eq:maxsim} over the unmasked candidates:
\begin{equation}
\mathcal{L}_{\text{mv}} = -\frac{1}{B}\sum_i \log\frac{\exp s(q_i,p_i^{+})}{\sum_{c\in\mathcal{C}_i\setminus\mathcal{M}_i}\exp s(q_i,c)} .
\end{equation}
A KD term matches the student's candidate distribution to that of a ColBERT teacher with scores $s^{T}$, over \emph{all} candidates, since the teacher already grades the near-positives:
\begin{equation}
\mathcal{L}_{\text{kd}} = \frac{1}{B}\sum_i \KL\!\Big(\softmax_{c\in\mathcal{C}_i}\big(s^{T}(q_i,c)/T\big)\ \Big\Vert\ \softmax_{c\in\mathcal{C}_i}\big(s(q_i,c)\big)\Big).
\end{equation}
The teacher is SauerkrautLM-MoEdernColBERT-27M for the 1.5M and 7.5M models and the 115M version for the 37.5M.
Teachers of different sizes produce targets of very different sharpness, so the temperature is calibrated rather than tuned: $T$ is chosen so that the teacher's targets have the same mean entropy as those of a reference ColBERT (the 1.5M) on the same score matrices,
\begin{equation}
\mathbb{E}_i\Big[H\big(\softmax(s^{T}(q_i,\cdot)/T)\big)\Big] = \mathbb{E}_i\Big[H\big(\softmax(s^{\text{ref}}(q_i,\cdot))\big)\Big],
\end{equation}
which gives $T=1.21$--$1.23$ for the 27M teacher and $T=1.48$ for the 115M.
The 115M teacher of the 37.5M model was not compared against the 27M teacher at that size; the runs that selected it compared it only with and without an added cross-encoder term (Section~\ref{sec:ablations}).
The stage-1 losses stay on throughout, so the stage-2 objective is
\begin{equation}
\mathcal{L}_{2} = \mathcal{L}_{1} + \mathcal{L}_{\text{mv}} + \mathcal{L}_{\text{kd}} .
\end{equation}
Training is counted in epochs over the 800k distillation texts, and every step also draws 128 query--passage pairs for $\mathcal{L}_{\text{mv}}$ and $\mathcal{L}_{\text{kd}}$.
The 1.5M and 7.5M models run 6 epochs (9,354 steps), so each of the 548k pairs is seen about 2.2 times; the 37.5M runs 4 epochs (6,236 steps), about one pass over its 807k pairs.

\begin{figure}[t]
\centering
\includegraphics[width=\linewidth]{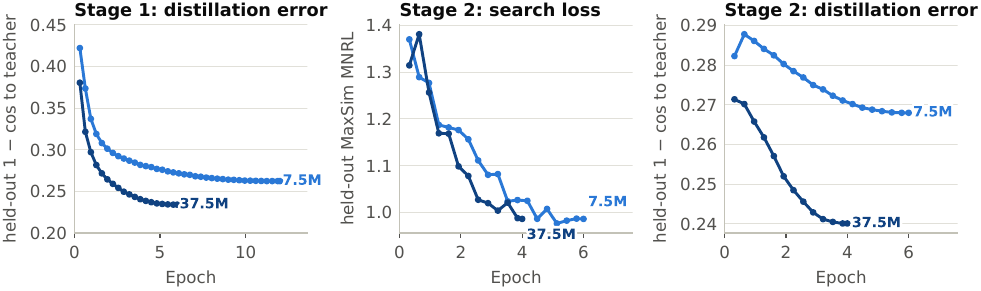}
\caption{Held-out training curves of the 7.5M and 37.5M models. \textbf{Left:} stage-1 distillation error $1-\cos(P\mathbf{v},\mathbf{t})$. \textbf{Middle:} stage-2 MaxSim MNRL on held-out pairs from the original 117k pairs. \textbf{Right:} the distillation error rises when the MaxSim losses start, then recovers to within 0.006 of its value at the end of stage 1, so the single vector is preserved while the search view is trained. Both models flatten by the end of each stage.}
\label{fig:curves}
\end{figure}

We chose a joint objective because of an early observation.
Starting from a pretrained 1.5M ColBERT, training only the single-vector view lowered the original MaxSim search average from 47.5 to 41.4.
With both views in the loss, the search view improved instead, and the single vector lost only 0.24 points.
We did not run a sequential control (single vector first, then a separate search head), so this motivates rather than proves the design.
Figure~\ref{fig:curves} (right) shows that the single vector is preserved during stage 2.

\subsection{Model selection}

Final checkpoints, teachers and data were selected on two sets that are disjoint from MTEB-BR.
The first is an external Portuguese dev set of MTEB tasks outside MTEB-BR: SICK-BR (STS and pair classification), MASSIVE intent classification and SIB-200 clustering for the single vector, and Belebele, XPQA, Mintaka and Wikipedia retrieval and reranking for MaxSim.
The second is \texttt{dev\_syn}.
MTEB-BR was computed for every run but not used to choose among them.
The base hyperparameters (loss weights, $\tau$, accent augmentation, and vocabulary and code sizes) were, however, inherited from an earlier 1.5M exploration that \emph{was} evaluated on MTEB-BR (Appendix~\ref{app:exploration}), so some adaptation to the benchmark remains.
All training ran on a single 48\,GB GPU (NVIDIA A6000) in fp32.

\section{Evaluation Setup}
\label{sec:eval}

MTEB-BR (\texttt{por}, v1) has 21 tasks in a set $\mathcal{T}$ of seven types: classification (3 tasks), clustering (5), multilabel classification (1), pair classification (2), STS (2), retrieval (6) and reranking (2).
The macro score averages the type means, so that every type weighs the same regardless of its number of tasks:
\begin{equation}
\text{Macro} = \frac{1}{|\mathcal{T}|}\sum_{\theta\in\mathcal{T}}\ \frac{1}{|\theta|}\sum_{k\in\theta} \text{score}_k .
\end{equation}
We report three numbers per model.
The \emph{single-model} score uses the MaxSim view on the eight search tasks and the single vector on the other 13, which is how a user would deploy one \dz{} model.
The \emph{single-vector} score uses the pooled vector on all 21 tasks, the same protocol as every other full entry on the leaderboard.
Finally, we report the retrieval and reranking averages of the MaxSim view on its own.
All scores use \texttt{mteb} 2.27.18 with the MTEB-BR task definitions.
All \dz{} scores come from the official leaderboard runs, and the baselines from the MTEB-BR leaderboard as of 8 December 2026 (162 full and 19 search-only entries, including the \dz{} ones).
The leaderboard reports 95\% bootstrap intervals over tasks: for a model near 49 macro they are about $\pm$3.8 points wide (for example, 48.7 [44.8, 52.4] for the 7.5M single vector), so differences of one or two points between single models are within benchmark noise.

\section{Results}

\subsection{Main results}

\begin{table}[t]
\centering
\caption{MTEB-BR results (macro of seven task types). \dz{} rows are single-model scores (MaxSim on the search tasks) unless marked SV (single vector only). Baselines are single-vector entries from the MTEB-BR leaderboard; the MoEdernColBERT rows are the search-only entries of the ColBERT models whose architecture \dz{} reuses (and two of which are its teachers).}
\label{tab:main}
\resizebox{\linewidth}{!}{%
\begin{tabular}{lrrrrrrrrr}
\toprule
Model & Params & Class & Clust & Multi & PairC & STS & Retr & Rerank & \textbf{Macro} \\
\midrule
\dz-1.5M            & 1.5M  & 65.0 & 38.6 & 22.8 & 59.1 & 59.5 & 50.2 & 45.0 & 48.6 \\
\dz-7.5M            & 7.5M  & 65.7 & 39.7 & 23.7 & 61.4 & 62.7 & 51.2 & 45.4 & 50.0 \\
\dz-37.5M           & 37.5M & 66.4 & 41.5 & 23.9 & 61.6 & 63.0 & 53.1 & 47.8 & 51.1 \\
\dz-1.5M (SV)       & 1.5M  & 65.0 & 38.6 & 22.8 & 59.1 & 59.5 & 40.0 & 36.8 & 46.0 \\
\dz-7.5M (SV)       & 7.5M  & 65.7 & 39.7 & 23.7 & 61.4 & 62.7 & 46.2 & 41.3 & 48.7 \\
\dz-37.5M (SV)      & 37.5M & 66.4 & 41.5 & 23.9 & 61.6 & 63.0 & 46.9 & 41.4 & 49.2 \\
\midrule
potion-base-8M~\citep{tulkens-vandongen-2024-model2vec} & 7.6M  & 56.3 & 14.1 & 20.5 & 55.3 & 56.2 & 25.5 & 26.8 & 36.4 \\
all-MiniLM-L6-v2~\citep{reimers-gurevych-2019-sbert} & 23M   & 56.2 & 31.7 & 20.2 & 55.1 & 54.7 & 29.1 & 30.2 & 39.6 \\
potion-multilingual-128M & 128M & 63.8 & 38.1 & 22.9 & 56.9 & 56.0 & 37.4 & 31.8 & 43.9 \\
e5-small-v2~\citep{wang-etal-2024-e5} & 33M   & 60.6 & 34.0 & 22.9 & 60.4 & 62.8 & 42.2 & 38.4 & 45.9 \\
blink-latin-26M     & 26.5M & 65.2 & 40.9 & 23.9 & 62.0 & 62.6 & 44.5 & 35.9 & 47.9 \\
F2LLM-v2-80M~\citep{f2llm-2025} & 80M   & 57.3 & 31.9 & 22.3 & 67.9 & 65.2 & 49.8 & 45.1 & 48.5 \\
paraphrase-multilingual-MiniLM-L12-v2 & 118M & 67.9 & 36.7 & 23.7 & 79.0 & 69.6 & 37.6 & 38.7 & 50.5 \\
granite-embedding-97m-multilingual-r2~\citep{ibm-2024-granite} & 97M & 66.3 & 47.5 & 22.9 & 66.7 & 68.3 & 55.7 & 48.8 & 53.7 \\
multilingual-e5-small~\citep{wang-etal-2024-e5} & 118M & 69.3 & 42.5 & 24.6 & 76.1 & 74.0 & 50.7 & 48.0 & 55.0 \\
\midrule
BM25 (bm25s, PT stemmer)~\citep{lu-2024-bm25s} & -- & & & & & & 53.8 & 35.0 & \multicolumn{1}{c}{search only} \\
MoEdernColBERT-1.5M~\citep{vago-2025-moedernbert} & 1.5M & & & & & & 48.9 & 43.2 & \multicolumn{1}{c}{search only} \\
MoEdernColBERT-27M & 27M & & & & & & 53.7 & 47.0 & \multicolumn{1}{c}{search only} \\
MoEdernColBERT-115M & 115M & & & & & & 56.6 & 52.6 & \multicolumn{1}{c}{search only} \\
Qwen3-Embedding-8B (teacher) & 7.6B & 75.1 & 57.5 & 27.3 & 88.7 & 80.7 & 66.9 & 59.4 & 65.1 \\
\bottomrule
\end{tabular}}
\end{table}

\begin{figure}[t]
\centering
\includegraphics[width=\linewidth]{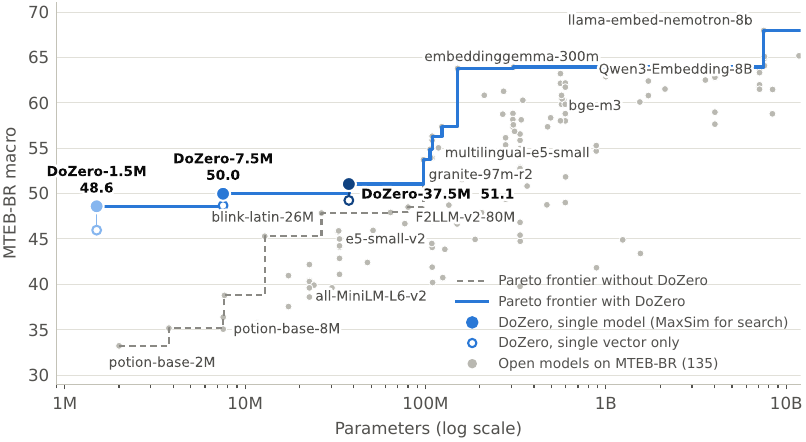}
\caption{Model size against MTEB-BR macro for the open models on the leaderboard. Each step of a frontier is the best score reachable at that size. \dz{} (blue) moves the frontier below 97M parameters; hollow circles show the single-vector-only scores.}
\label{fig:pareto}
\end{figure}

Table~\ref{tab:main} compares \dz{} with small models from the MTEB-BR leaderboard, and Figure~\ref{fig:pareto} places it among all open models.
The 7.5M model scores 50.0, above every model with fewer than 97M parameters on the leaderboard.
Its single vector alone scores 48.7, still above F2LLM-v2-80M (48.5) and the static blink-latin-26M (47.9).
The 1.5M model, with a fifth of the parameters, stays within 1.4 points of the 7.5M.
Given the bootstrap intervals of Section~\ref{sec:eval}, these are differences in position on the leaderboard rather than significant gaps: the 7.5M single vector (48.7) and F2LLM-v2-80M (48.5) are statistically tied.

\begin{figure}[t]
\centering
\includegraphics[width=\linewidth]{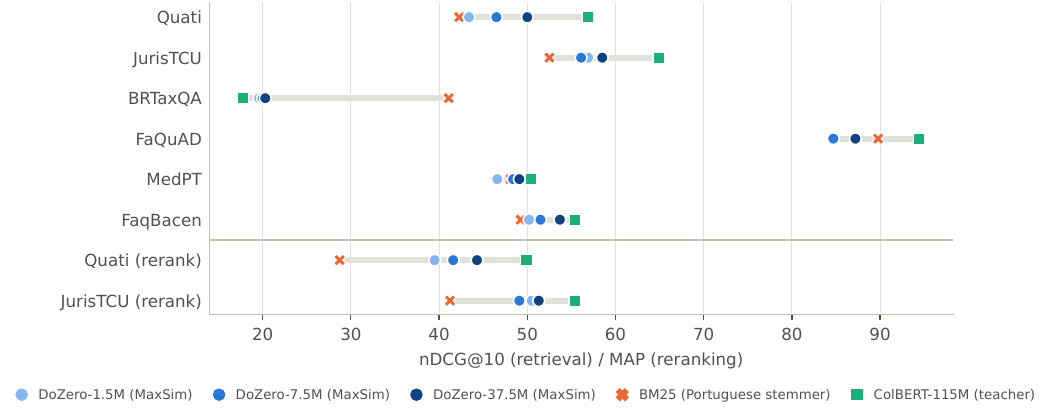}
\caption{MaxSim view on the eight MTEB-BR search tasks, against BM25 and the ColBERT-115M teacher. The grey bar spans the range of the five systems.}
\label{fig:search}
\end{figure}

In retrieval, the MaxSim view brings the students close to a strong lexical baseline, BM25 with a Portuguese stemmer (50.2, 51.2 and 53.1 against 53.8), and in reranking it is well above it (45.0--47.8 against 35.0).
Against the ColBERT models with the same architecture, the MaxSim view of \dz-1.5M improves on MoEdernColBERT-1.5M by 1.3 points in retrieval and 1.8 in reranking, while \dz-37.5M is roughly level with MoEdernColBERT-27M (53.1 and 47.8 against 53.7 and 47.0), so the recipe's main gain is the added single-vector view rather than better search.
Figure~\ref{fig:search} breaks this down by task.
The 37.5M model beats BM25 on four of the six retrieval tasks, and all three students beat it on both reranking tasks.
The two exceptions are lexical by nature.
On BRTaxQA, a tax-law collection with long, terminology-heavy passages, BM25 doubles the neural scores and even the ColBERT teacher is weak.
On FaQuAD, whose questions were written from the passages and reuse their words, BM25 is close to the teacher.
On the other four retrieval tasks, the 37.5M model sits between BM25 and its teacher.

The gap to multilingual-e5-small, the strongest model below 120M parameters, is uneven across task types.
The 7.5M model trails it by 5.0 macro, but is ahead in retrieval (+0.5) and close in classification, clustering, multilabel classification and reranking.
The difference is concentrated in pair classification ($-14.7$) and STS ($-11.3$), which alone account for 3.7 of the 5.0 points; Section~\ref{sec:gap} returns to this.

\subsection{CPU speed}

\begin{table}[!htbp]
\centering
\caption{CPU throughput on an AMD EPYC 7B12 (four cores, PyTorch 2.15, sentence-transformers 6.3), tokenization, pooling and normalization included; median of three runs after a warm-up. Passages have $\sim$130 tokens and are encoded in batches of 32; queries in batches of 32; latency is for one query at a time. MTEB-BR is the macro from Table~\ref{tab:main} (single model for \dz). $^\ddagger$Unusually slow on CPU in this setup; not investigated.}
\label{tab:speed}
\resizebox{\linewidth}{!}{%
\begin{tabular}{lrrrrrr}
\toprule
Model & Params & MTEB-BR & Passages/s (4 threads) & Passages/s (1 thread) & Queries/s & Latency (ms) \\
\midrule
\dz-1.5M  & 1.5M  & 48.6 & \textbf{390} & \textbf{211} & \textbf{2,421} & \textbf{2.4} \\
\dz-7.5M  & 7.5M  & 50.0 & 80 & 34 & 587 & 8.5 \\
\dz-37.5M & 37.6M & 51.1 & 30 & 13 & 207 & 26.9 \\
\midrule
all-MiniLM-L6-v2 & 22.7M & 39.6 & 31 & 12 & 261 & 8.4 \\
e5-small-v2 & 33.4M & 45.9 & 16 & 6 & 125 & 16.4 \\
paraphrase-multilingual-MiniLM-L12-v2 & 117.7M & 50.5 & 30 & 11 & 169 & 14.0 \\
multilingual-e5-small & 117.7M & 55.0 & 22 & 8 & 147 & 15.4 \\
granite-embedding-97m-multilingual-r2$^\ddagger$ & 97.4M & 53.7 & 3 & 1 & 19 & 43.1 \\
F2LLM-v2-80M$^\ddagger$ & 80.1M & 48.5 & 2 & -- & 15 & 54.8 \\
\midrule
potion-base-8M (static) & 7.6M & 36.4 & 2,981 & 6,054 & 15,866 & 0.2 \\
blink-latin-26M (static) & 26.5M & 47.9 & 3,247 & 6,521 & 19,550 & 0.2 \\
potion-multilingual-128M (static) & 128.1M & 43.9 & 2,191 & 4,591 & 17,756 & 0.2 \\
\bottomrule
\end{tabular}}
\end{table}

\begin{figure}[!htbp]
\centering
\includegraphics[width=\linewidth]{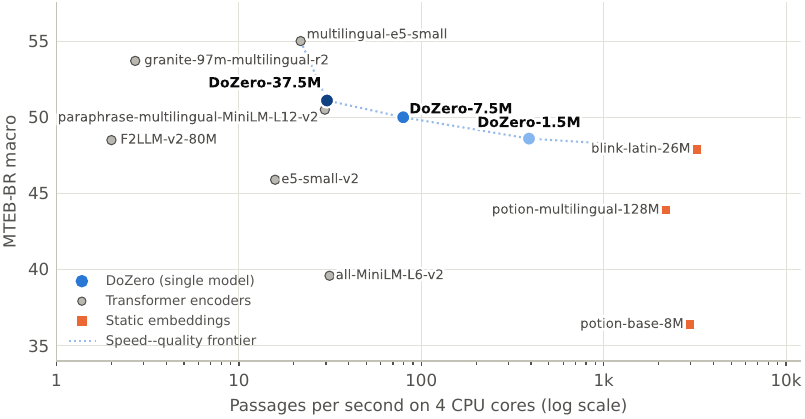}
\caption{CPU throughput against MTEB-BR macro (data of Table~\ref{tab:speed}). The dotted line joins the models that no other model beats on both axes: the three \dz{} models, multilingual-e5-small and the static blink-latin-26M.}
\label{fig:speed}
\end{figure}

Table~\ref{tab:speed} and Figure~\ref{fig:speed} measure every model on the same machine, through the same \texttt{encode} call, with the process pinned to four cores of an AMD EPYC 7B12.
The 7.5M model encodes 80 passages per second, 3.7 times as many as multilingual-e5-small, and the 1.5M model encodes 390, about 18 times as many.
Among transformer encoders, the 1.5M model is the fastest by a wide margin, and the 7.5M has the highest passage throughput of the rest; for single queries, all-MiniLM-L6-v2 is about as fast (8.4 against 8.5\,ms).
In the table, only multilingual-e5-small, granite-embedding-97m-multilingual-r2, paraphrase-multilingual-MiniLM-L12-v2 and \dz-37.5M score higher than the 7.5M.
For indexing on CPU, the 7.5M therefore offers about 91\% of multilingual-e5-small's MTEB-BR score at 3.7 times its throughput.

Static embeddings are two orders of magnitude faster than any encoder, but the best of them, blink-latin-26M, scores 2.1 points below the 7.5M and 0.7 below the 1.5M, and their retrieval is much weaker (Table~\ref{tab:main}).

The 37.5M model runs at the speed of all-MiniLM-L6-v2 and paraphrase-multilingual-MiniLM-L12-v2 and scores above both, so it also sits on the frontier; but it needs 2.6 times the CPU time of the 7.5M for +1.1 macro, which is why we recommend the 7.5M.
The MaxSim view has the same encoder cost plus a $d\times128$ linear head; its extra cost lies in storage and scoring rather than in encoding.
A passage of $\sim$130 tokens takes about 33\,kB as 128-dimensional fp16 token vectors, against 0.5\,kB for the 256-dimensional single vector of the 7.5M; we did not measure end-to-end MaxSim search time.
The static models run faster with one thread than with four because their per-call work is too small to amortize thread scheduling.
In a separate run that compared both backends under the same harness, PyTorch was 1.3--1.7 times faster than ONNX Runtime for batches with the 1.5M and 7.5M, and 1.8--3 times faster with the 37.5M; for one query at a time, ONNX Runtime was faster only for the 1.5M (1.7 against 2.4\,ms), and slower for the 7.5M (9.3 against 8.6\,ms).
The fp32 ONNX export matches PyTorch to $10^{-5}$, and a GGUF export for a patched llama.cpp reaches a mean cosine of 0.999996 at F16.

\subsection{Ablations}
\label{sec:ablations}

\begin{table}[!htbp]
\centering
\caption{Ablations (MTEB-BR macro, single model unless noted). \textbf{(a)} Initialization of a 1.5M student. Top: stage 1 only, single vector, same recipe (12 epochs over 800k texts). Bottom: the full two-view model after the same stage~2 (27M teacher, 548k pairs). \textbf{(b)} KD teacher for a 1.5M student initialized from the pretrained ColBERT-1.5M (so the first teacher is also its ancestor), 3 epochs on the 117k original pairs; pplx scores were multiplied by the given scale before the softmax. \textbf{(c)} Stage 2 of the 7.5M model: the first four rows use 3 epochs (4,689 steps, about five passes over the 117k original pairs) with in-batch negatives only. Each row changes data, negatives and steps together, so the rows are not matched ablations.}
\label{tab:ablation}
\resizebox{\linewidth}{!}{%
\begin{tabular}{llr}
\toprule
 & Setup & Macro \\
\midrule
\multirow{4}{*}{(a) Initialization} & SauerkrautLM-MoEdernColBERT-1.5M weights, Portuguese tokenizer & 44.45 (SV) \\
 & random weights (\dz) & \textbf{44.58} (SV) \\
 & pretrained weights and MaxSim head, full model & \textbf{48.73} \\
 & random weights (\dz-1.5M), full model & 48.60 \\
\midrule
\multirow{4}{*}{(b) Teacher, 1.5M student} & ColBERT-1.5M (same size as the student) & \textbf{46.97} \\
 & pplx-embed-v2-late-0.6b, scale $\times$32 & 45.80 \\
 & pplx-embed-v2-late-0.6b, scale $\times$250 & 45.90 \\
 & pplx-embed-v2-late-0.6b, scale $\times$400 & 45.75 \\
\midrule
\multirow{6}{*}{(c) Stage 2, 7.5M student} & KD teacher ColBERT-1.5M & 46.98 \\
 & KD teacher ColBERT-27M & 47.77 \\
 & KD teacher ColBERT-115M & 47.38 \\
 & KD teacher Qwen3-8B cosines & 46.87 \\
 & ColBERT-27M + 70k synthetic pairs & 48.61 \\
 & ColBERT-27M + 431k synthetic pairs + hard negatives, 6 epochs & \textbf{49.94} \\
\bottomrule
\end{tabular}}
\end{table}

Table~\ref{tab:ablation} collects the ablations.

\paragraph{Pretraining helps search, not the single vector.}
Initializing a 1.5M student from the weights of SauerkrautLM-MoEdernColBERT-1.5M, a pretrained model with the same architecture, gives 44.45 after stage 1, against 44.58 from random weights (part~a).
For the single vector the difference is within noise.
The two students differ in profile: the one trained from scratch is better in classification (+2.1), pair classification (+2.5) and STS (+1.3), and worse in clustering ($-3.2$) and search ($-1.1$).
After stage~2 the picture is mixed: the pretrained start, which also keeps the pretrained MaxSim head, reaches higher MaxSim retrieval (53.0 against 50.2) and external-dev MaxSim (65.3 against 62.6), but a lower external-dev single vector (53.1 against 55.9), and the same macro (48.73 against 48.60).
We release the from-scratch model so that no pretrained weights enter \dz; the pretrained start is a reasonable alternative when search matters most.

\paragraph{A much larger teacher hurt in one experiment.}
Part~(b) distills a 1.5M student either from a ColBERT of its own size, which is also the student's own pretrained ancestor, or from pplx-embed-v2-late-0.6b~\citep{pplx-2026-embedv2}, a late-interaction model about 400 times larger and much stronger on MTEB-BR.
The large teacher fits the training pairs better (MaxSim training loss 0.50--0.63 against 0.85), but generalizes worse: search drops by about three points (retrieval 46.5 against 49.6), and no temperature recovers it.
This is consistent with the capacity gap known from distillation~\citep{cho-hariharan-2019-efficacy,mirzadeh-etal-2020-ta}, but it rests on a single large teacher with a different tokenizer and much flatter score distribution, a single run per setting, and a student that descends from the small teacher, so other explanations remain open.
Among ColBERT teachers of 1.5M to 115M parameters we saw no such effect (part~c, and 48.60 against 48.51 for the 1.5M with the 27M and 1.5M teachers).
It is one reason why we distill MaxSim from ColBERT teachers of 27M--115M parameters rather than from the 8B single-vector teacher.

\paragraph{More data mattered more than the teacher.}
For the 7.5M model (part~c), the choice among four teachers moves the score by less than one point, and the 8B teacher used as a MaxSim target through its cosines is the weakest.
Adding 70k synthetic pairs adds +0.8 over the best teacher, and 431k pairs with mined hard negatives and more steps add another +1.3, for 49.94 (50.0 in the official run).
We did not train without KD, and the data rows also change negatives and the number of steps, so these rows show the size of the combined effect rather than isolate one factor.

\paragraph{Other checks.}
Varying the number of active experts at inference without retraining, from one to eight, never beat the training value $k=2$ on the external dev set beyond noise.
During the 37.5M round we also tested listwise KD from the cross-encoder Qwen3-Reranker-0.6B~\citep{qwen-2025-reranker} over the mined negatives, in short runs with a 1.5M student; it improved external-dev MaxSim by 0.15 and \texttt{dev\_syn} top-1 by 0.6, below our adoption threshold, so it was not used.

\section{Scaling and the Supervision Gap}
\label{sec:gap}

\begin{table}[!htbp]
\centering
\caption{Scaling the student. The external dev set has Portuguese MTEB tasks outside MTEB-BR. The 37.5M model also used a third query round and the 115M teacher.}
\label{tab:scaling}
\begin{tabular}{lrrr}
\toprule
 & 1.5M & 7.5M & 37.5M \\
\midrule
MTEB-BR, single model & 48.6 & 50.0 & 51.1 \\
MTEB-BR, single vector & 46.0 & 48.7 & 49.2 \\
MaxSim retrieval / reranking & 50.2 / 45.0 & 51.2 / 45.4 & 53.1 / 47.8 \\
External dev, MaxSim & 62.6 & 64.3 & 64.9 \\
External dev, single vector & 55.9 & 55.9 & 56.8 \\
\texttt{dev\_syn} top-1, MaxSim & 77.0 & 77.0 & 79.8 \\
\bottomrule
\end{tabular}
\end{table}

Going from 7.5M to 37.5M parameters, or 2.7 times the active parameters, adds 1.1 macro, and only 0.6 for the single vector (49.25 against 48.68; Table~\ref{tab:scaling}).
The gains concentrate in clustering (+1.7) and in the MaxSim view (+1.9 retrieval, +2.4 reranking), while pair classification and STS barely move (+0.2 and +0.3).
The 37.5M curves in Figure~\ref{fig:curves} flatten by the end of stage 2, so more epochs on the same data are unlikely to help much.
Its stage-1 distillation error is clearly lower (0.234 against 0.262), yet this does not translate into better pair classification or STS.

This comparison is not a controlled capacity ablation.
Besides its size, the 37.5M model saw 259k more synthetic pairs, was distilled from the 115M ColBERT instead of the 27M, ran fewer epochs in both stages, and saw each pair about once instead of about 2.2 times.
A dense control with matched active parameters was not run, so the result should be read as an observation about this recipe, not as a scaling law.

\begin{figure}[!htbp]
\centering
\includegraphics[width=\linewidth]{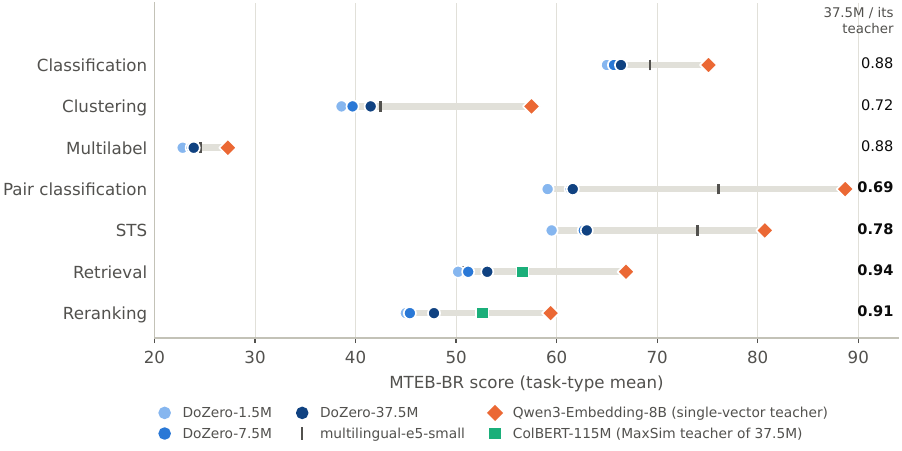}
\caption{Students against teachers for each MTEB-BR task type. The numbers on the right are the 37.5M score divided by the score of the teacher that supervises that view: Qwen3-Embedding-8B for the single vector and ColBERT-115M for the MaxSim view (retrieval and reranking). The three student sizes are close together everywhere; the gap to the teacher is small for search and large for pair classification and STS.}
\label{fig:gap}
\end{figure}

Comparing each view with the teacher that supervises it (Figure~\ref{fig:gap}) separates two regimes.
For search, the students are close to their ceiling: the MaxSim views of the 1.5M and 7.5M reach 93--97\% of the 27M teacher's retrieval and reranking scores, and the 37.5M reaches 94\% and 91\% of the 115M teacher's.
For pair classification and STS, they are far from it: the single vectors recover only 67--69\% and 74--78\% of the 8B teacher's scores, and the three student sizes are within 2.5 and 3.5 points of each other.
These tasks require fine-grained judgements, such as telling a paraphrase from a contradiction.
In-batch relational distillation over random web passages rarely produces such near pairs, and the only supervised pair signal in stage 1 was positives-only MNRL.
One reading is that larger students learn the same incomplete signal more precisely, which is consistent with their lower distillation error but unchanged pair scores; a capacity or tokenization limit of the single-vector view would produce similar numbers, and only a targeted experiment, such as adding contradiction negatives to stage~1, can separate the two.

The analysis suggests two levers that a larger student alone does not pull.
For search, a stronger teacher would raise the ceiling: Qwen3-8B scores 66.9 in retrieval against 56.6 for the 115M ColBERT, and its scores over the mined negatives can be computed once from stored vectors; the capacity gap of Section~\ref{sec:ablations} suggests using it for the larger students first.
For the single vector, supervision aimed at the pair structure, such as NLI triplets with contradictions as hard negatives and graded STS targets, addresses exactly the types where the gap is largest.

\section{Limitations}

Each configuration was trained once, and the benchmark's own bootstrap intervals are several points wide, so differences of one or two points should be read with care.
The base hyperparameters were tuned on MTEB-BR in an earlier exploration, and the author also maintains MTEB-BR; the external dev set mitigates this, but does not remove it.
The scaling comparison changes data, teacher and schedule together with model size, as discussed in Section~\ref{sec:gap}.
The work covers Brazilian Portuguese only, and training passages have at most 100 words, so behaviour on long documents and on European Portuguese was not studied.
Lowercasing removes case information, training passages are short (at most 128 tokens in stage 1 and 180 for documents in stage 2) while evaluation uses up to 512 tokens, and decontamination covers our training data but not the data the teachers were trained on.
Only numbers formatted as CPF were masked in the released web text; other personal data in FineWeb-2 passages were not filtered.
We did not compare MoE against a dense feed-forward layer, nor the factorized embedding against a full table.
Finally, CPU throughput was measured on a single machine type with PyTorch fp32 for every model, and other hardware or optimized runtimes may rank the models differently.

\section{Conclusion}

\dz{} shows that Portuguese embedding models with 1.5M--7.5M parameters, trained from scratch on a single GPU, reach 48.6--50.0 on MTEB-BR while encoding several times faster on CPU than comparable encoders.
They serve search through a late-interaction view and every other task through a pooled vector from the same encoder.
Pretrained weights were not needed for the single vector, more synthetic data mattered more than the choice among ColBERT teachers, and in our one test a teacher close to the student's size distilled better than a much larger one.
Making the student five times larger helps little, and the comparison with the teachers points to the supervision signal, especially for pair classification and STS, as the main lever for future work.

\section*{Availability}
The code is available at \url{https://github.com/tardellirs/dozero-embed}.
The models are on the Hugging Face Hub as \texttt{tardellirs/DoZero-Embed-PT-1.5M}, \texttt{tardellirs/DoZero-Embed-PT-7.5M} and \texttt{tardellirs/DoZero-Embed-PT-37.5M}, with ONNX exports, and GGUF exports for the two smaller models.
The training data are released as DoZero-Distill-PT (passages, sentences, pairs and Qwen3-8B vectors) and DoZero-Queries-PT (690,021 query--passage pairs with 64 mined negatives each: 430,892 from the first two rounds and 259,129 from the third, used for the 37.5M).
Everything is released under Apache-2.0 or under the licenses of the sources (FineWeb-2: ODC-By; ExtraGLUE: MIT).

\section*{Acknowledgements}
We thank VAGO Solutions for releasing the MoEdernBERT architecture code and the MoEdernColBERT models under Apache-2.0, the Qwen team for Qwen3-Embedding and Qwen3-Reranker, Hugging Face for FineWeb-2, and PORTULAN for ExtraGLUE.
AI assistants were used to help write code and edit the text; the author is responsible for all content.

\bibliographystyle{plainnat}
\bibliography{references_mtebbr,references_new}

\begin{thebibliography}{50}
\providecommand{\natexlab}[1]{#1}
\providecommand{\url}[1]{\texttt{#1}}
\expandafter\ifx\csname urlstyle\endcsname\relax
  \providecommand{\doi}[1]{doi: #1}\else
  \providecommand{\doi}{doi: \begingroup \urlstyle{rm}\Url}\fi

\bibitem[Ainslie et~al.(2023)Ainslie, Lee-Thorp, de~Jong, Zemlyanskiy,
  Lebr{\'o}n, and Sanghai]{ainslie-etal-2023-gqa}
Joshua Ainslie, James Lee-Thorp, Michiel de~Jong, Yury Zemlyanskiy, Federico
  Lebr{\'o}n, and Sumit Sanghai.
\newblock {GQA}: Training generalized multi-query transformer models from
  multi-head checkpoints.
\newblock In \emph{Proceedings of EMNLP 2023}, pages 4895--4901, 2023.

\bibitem[Awasthy et~al.(2026)Awasthy, Trivedi, Yang, Barker, Li, Iyer, Franz,
  Bross, Doshi, Vignesh, Kumar, Ward, Daniels, Lee, Lastras, Sen, and
  Florian]{ibm-2024-granite}
Parul Awasthy, Aashka Trivedi, Yushu Yang, Ken Barker, Yulong Li, Bhavani Iyer,
  Martin Franz, Juergen Bross, Meet Doshi, P~Vignesh, Vishwajeet Kumar, Todd
  Ward, Abraham Daniels, Madison Lee, Luis Lastras, Jaydeep Sen, and Radu
  Florian.
\newblock Granite embedding multilingual {R2} models.
\newblock arXiv:2605.13521, 2026.

\bibitem[Bonifacio et~al.(2022)Bonifacio, Abonizio, Fadaee, and
  Nogueira]{bonifacio-etal-2022-inpars}
Luiz Bonifacio, Hugo Abonizio, Marzieh Fadaee, and Rodrigo Nogueira.
\newblock {InPars}: Data augmentation for information retrieval using large
  language models.
\newblock arXiv:2202.05144, 2022.

\bibitem[Chaffin and Sourty(2025)]{chaffin-sourty-2025-pylate}
Antoine Chaffin and Rapha{\"e}l Sourty.
\newblock {PyLate}: Flexible training and retrieval for late interaction
  models.
\newblock arXiv:2508.03555, 2025.

\bibitem[Chen et~al.(2024)Chen, Xiao, Zhang, Luo, Lian, and
  Liu]{chen-etal-2024-bge-m3}
Jianlyu Chen, Shitao Xiao, Peitian Zhang, Kun Luo, Defu Lian, and Zheng Liu.
\newblock {M}3-embedding: Multi-linguality, multi-functionality,
  multi-granularity text embeddings through self-knowledge distillation.
\newblock In \emph{Findings of the Association for Computational Linguistics:
  {ACL} 2024}, pages 2318--2335, Bangkok, Thailand, August 2024. Association
  for Computational Linguistics.
\newblock \doi{10.18653/v1/2024.findings-acl.137}.
\newblock URL \url{https://aclanthology.org/2024.findings-acl.137/}.

\bibitem[Cho and Hariharan(2019)]{cho-hariharan-2019-efficacy}
Jang~Hyun Cho and Bharath Hariharan.
\newblock On the efficacy of knowledge distillation.
\newblock In \emph{Proceedings of the IEEE/CVF International Conference on
  Computer Vision}, pages 4794--4802, 2019.

\bibitem[Dai et~al.(2024)Dai, Deng, Zhao, Xu, Gao, Chen, Li, Zeng, Yu, Wu,
  et~al.]{dai-etal-2024-deepseekmoe}
Damai Dai, Chengqi Deng, Chenggang Zhao, R.~X. Xu, Huazuo Gao, Deli Chen,
  Jiashi Li, Wangding Zeng, Xingkai Yu, Y.~Wu, et~al.
\newblock {DeepSeekMoE}: Towards ultimate expert specialization in
  mixture-of-experts language models.
\newblock arXiv:2401.06066, 2024.

\bibitem[Dai et~al.(2023)Dai, Zhao, Ma, Luan, Ni, Lu, Bakalov, Guu, Hall, and
  Chang]{dai-etal-2023-promptagator}
Zhuyun Dai, Vincent~Y. Zhao, Ji~Ma, Yi~Luan, Jianmo Ni, Jing Lu, Anton Bakalov,
  Kelvin Guu, Keith~B. Hall, and Ming-Wei Chang.
\newblock Promptagator: Few-shot dense retrieval from 8 examples.
\newblock In \emph{International Conference on Learning Representations}, 2023.

\bibitem[Enevoldsen et~al.(2025)Enevoldsen, Chung,
  et~al.]{enevoldsen-etal-2025-mmteb}
Kenneth Enevoldsen, Isaac Chung, et~al.
\newblock {MMTEB}: Massive multilingual text embedding benchmark.
\newblock In \emph{Proceedings of the 13th International Conference on Learning
  Representations}, 2025.
\newblock arXiv:2502.13595.

\bibitem[Fedus et~al.(2022)Fedus, Zoph, and Shazeer]{fedus-etal-2022-switch}
William Fedus, Barret Zoph, and Noam Shazeer.
\newblock Switch transformers: Scaling to trillion parameter models with simple
  and efficient sparsity.
\newblock \emph{Journal of Machine Learning Research}, 23\penalty0
  (120):\penalty0 1--39, 2022.

\bibitem[Gomes et~al.(2025)Gomes, Branco, Silva, Rodrigues, and
  Santos]{rodrigues-etal-2025-serafim}
Lu{\'\i}s Gomes, Ant{\'o}nio Branco, Jo{\~a}o Silva, Jo{\~a}o Rodrigues, and
  Rodrigo Santos.
\newblock Open sentence embeddings for {P}ortuguese with the {S}erafim {PT}*
  encoders family.
\newblock In Manuel~Filipe Santos, Jos{\'e} Machado, Paulo Novais, Paulo
  Cortez, and Pedro~Miguel Moreira, editors, \emph{Progress in Artificial
  Intelligence -- 23rd {EPIA} Conference on Artificial Intelligence, {EPIA}
  2024}, pages 267--279, Cham, 2025. Springer.
\newblock \doi{10.1007/978-3-031-73503-5_22}.
\newblock arXiv:2407.19527.

\bibitem[Henderson et~al.(2017)Henderson, Al-Rfou, Strope, Sung, Luk{\'a}cs,
  Guo, Kumar, Miklos, and Kurzweil]{henderson-etal-2017-smartreply}
Matthew Henderson, Rami Al-Rfou, Brian Strope, Yun-Hsuan Sung, L{\'a}szl{\'o}
  Luk{\'a}cs, Ruiqi Guo, Sanjiv Kumar, Balint Miklos, and Ray Kurzweil.
\newblock Efficient natural language response suggestion for smart reply.
\newblock arXiv:1705.00652, 2017.

\bibitem[Hofst{\"a}tter et~al.(2020)Hofst{\"a}tter, Althammer, Schr{\"o}der,
  Sertkan, and Hanbury]{hofstatter-etal-2020-crossarch}
Sebastian Hofst{\"a}tter, Sophia Althammer, Michael Schr{\"o}der, Mete Sertkan,
  and Allan Hanbury.
\newblock Improving efficient neural ranking models with cross-architecture
  knowledge distillation.
\newblock arXiv:2010.02666, 2020.

\bibitem[Jha et~al.(2024)Jha, Wang, G{\"u}nther, Mastrapas, Sturua, Mohr,
  Koukounas, Akram, Wang, and Xiao]{jha-etal-2024-jinacolbert}
Rohan Jha, Bo~Wang, Michael G{\"u}nther, Georgios Mastrapas, Saba Sturua,
  Isabelle Mohr, Andreas Koukounas, Mohammad~Kalim Akram, Nan Wang, and Han
  Xiao.
\newblock {Jina-ColBERT-v2}: A general-purpose multilingual late interaction
  retriever.
\newblock arXiv:2408.16672, 2024.

\bibitem[Jiao et~al.(2020)Jiao, Yin, Shang, Jiang, Chen, Li, Wang, and
  Liu]{jiao-etal-2020-tinybert}
Xiaoqi Jiao, Yichun Yin, Lifeng Shang, Xin Jiang, Xiao Chen, Linlin Li, Fang
  Wang, and Qun Liu.
\newblock {TinyBERT}: Distilling {BERT} for natural language understanding.
\newblock In \emph{Findings of EMNLP 2020}, pages 4163--4174, 2020.

\bibitem[Khattab and Zaharia(2020)]{khattab-zaharia-2020-colbert}
Omar Khattab and Matei Zaharia.
\newblock {ColBERT}: Efficient and effective passage search via contextualized
  late interaction over {BERT}.
\newblock In \emph{Proceedings of the 43rd International ACM SIGIR Conference
  on Research and Development in Information Retrieval}, pages 39--48, 2020.

\bibitem[Kudo(2018)]{kudo-2018-subword}
Taku Kudo.
\newblock Subword regularization: Improving neural network translation models
  with multiple subword candidates.
\newblock In \emph{Proceedings of ACL 2018}, pages 66--75, 2018.

\bibitem[Lan et~al.(2020)Lan, Chen, Goodman, Gimpel, Sharma, and
  Soricut]{lan-etal-2020-albert}
Zhenzhong Lan, Mingda Chen, Sebastian Goodman, Kevin Gimpel, Piyush Sharma, and
  Radu Soricut.
\newblock {ALBERT}: A lite {BERT} for self-supervised learning of language
  representations.
\newblock In \emph{International Conference on Learning Representations}, 2020.

\bibitem[Lee et~al.(2024)Lee, Dai, Ren, Chen, Cer, Cole, Hui, Boratko, Kapadia,
  Ding, et~al.]{lee-etal-2024-gecko}
Jinhyuk Lee, Zhuyun Dai, Xiaoqi Ren, Blair Chen, Daniel Cer, Jeremy~R. Cole,
  Kai Hui, Michael Boratko, Rajvi Kapadia, Wen Ding, et~al.
\newblock Gecko: Versatile text embeddings distilled from large language
  models.
\newblock arXiv:2403.20327, 2024.

\bibitem[L{\`u}(2024)]{lu-2024-bm25s}
Xing~Han L{\`u}.
\newblock {BM25S}: Orders of magnitude faster lexical search via eager sparse
  scoring.
\newblock arXiv:2407.03618, 2024.

\bibitem[Merrick et~al.(2024)Merrick, Xu, Nuti, and
  Campos]{merrick-etal-2024-arctic}
Luke Merrick, Danmei Xu, Gaurav Nuti, and Daniel Campos.
\newblock Arctic-embed: Scalable, efficient, and accurate text embedding
  models.
\newblock arXiv:2405.05374, 2024.

\bibitem[Mirzadeh et~al.(2020)Mirzadeh, Farajtabar, Li, Levine, Matsukawa, and
  Ghasemzadeh]{mirzadeh-etal-2020-ta}
Seyed~Iman Mirzadeh, Mehrdad Farajtabar, Ang Li, Nir Levine, Akihiro Matsukawa,
  and Hassan Ghasemzadeh.
\newblock Improved knowledge distillation via teacher assistant.
\newblock In \emph{Proceedings of the AAAI Conference on Artificial
  Intelligence}, volume~34, pages 5191--5198, 2020.

\bibitem[Moreira et~al.(2024)Moreira, Osmulski, Xu, Ak, Schifferer, and
  Oldridge]{moreira-etal-2024-nvretriever}
Gabriel de Souza~P. Moreira, Radek Osmulski, Mengyao Xu, Ronay Ak, Benedikt
  Schifferer, and Even Oldridge.
\newblock {NV-Retriever}: Improving text embedding models with effective
  hard-negative mining.
\newblock arXiv:2407.15831, 2024.

\bibitem[Muennighoff et~al.(2023)Muennighoff, Tazi, Magne, and
  Reimers]{muennighoff-etal-2023-mteb}
Niklas Muennighoff, Nouamane Tazi, Loic Magne, and Nils Reimers.
\newblock {MTEB}: Massive text embedding benchmark.
\newblock In \emph{Proceedings of the 17th Conference of the European Chapter
  of the Association for Computational Linguistics}, pages 2014--2037,
  Dubrovnik, Croatia, May 2023. Association for Computational Linguistics.
\newblock URL \url{https://aclanthology.org/2023.eacl-main.148}.

\bibitem[Nussbaum and Duderstadt(2025)]{nussbaum-duderstadt-2025-moe}
Zach Nussbaum and Brandon Duderstadt.
\newblock Training sparse mixture of experts text embedding models.
\newblock arXiv:2502.07972, 2025.

\bibitem[Okamura et~al.(2026)Okamura, Alcoforado, and
  Reali~Costa]{okamura-etal-2026-mtebpt}
Lucas Hideki~Takeuchi Okamura, Alexandre Alcoforado, and Anna~Helena
  Reali~Costa.
\newblock Beyond multilingual averages: {MTEB}-{PT}, a benchmark for
  {P}ortuguese sentence encoders, 2026.
\newblock arXiv:2607.04071. Accepted at BRACIS 2026.

\bibitem[Os{\'o}rio et~al.(2024)Os{\'o}rio, Leite, Lopes~Cardoso, Gomes,
  Rodrigues, Santos, and Branco]{osorio-etal-2024-extraglue}
Tom{\'a}s~Freitas Os{\'o}rio, Bernardo Leite, Henrique Lopes~Cardoso, Lu{\'i}s
  Gomes, Jo{\~a}o Rodrigues, Rodrigo Santos, and Ant{\'o}nio Branco.
\newblock {PORTULAN} {E}xtra{GLUE} datasets and models: Kick-starting a
  benchmark for the neural processing of {P}ortuguese.
\newblock In Pierre Zweigenbaum, Reinhard Rapp, and Serge Sharoff, editors,
  \emph{Proceedings of the 17th Workshop on Building and Using Comparable
  Corpora (BUCC) @ LREC-COLING 2024}, pages 24--34, Torino, Italia, May 2024.
  ELRA and ICCL.
\newblock URL \url{https://aclanthology.org/2024.bucc-1.3/}.

\bibitem[Penedo et~al.(2025)Penedo, Kydl{\'i}{\v{c}}ek, Sabol{\v{c}}ec,
  Messmer, Foroutan, Kargaran, Raffel, Jaggi, Von~Werra, and
  Wolf]{penedo-etal-2025-fineweb2}
Guilherme Penedo, Hynek Kydl{\'i}{\v{c}}ek, Vinko Sabol{\v{c}}ec, Bettina
  Messmer, Negar Foroutan, Amir~Hossein Kargaran, Colin Raffel, Martin Jaggi,
  Leandro Von~Werra, and Thomas Wolf.
\newblock {FineWeb2}: One pipeline to scale them all -- adapting pre-training
  data processing to every language.
\newblock arXiv:2506.20920, 2025.

\bibitem[{Perplexity AI}(2026)]{pplx-2026-embedv2}
{Perplexity AI}.
\newblock {pplx-embed-v2-late-0.6b}, 2026.
\newblock Model card,
  \url{https://huggingface.co/perplexity-ai/pplx-embed-v2-late-0.6b}.

\bibitem[Qu et~al.(2021)Qu, Ding, Liu, Liu, Ren, Zhao, Dong, Wu, and
  Wang]{qu-etal-2021-rocketqa}
Yingqi Qu, Yuchen Ding, Jing Liu, Kai Liu, Ruiyang Ren, Wayne~Xin Zhao, Daxiang
  Dong, Hua Wu, and Haifeng Wang.
\newblock {RocketQA}: An optimized training approach to dense passage retrieval
  for open-domain question answering.
\newblock In \emph{Proceedings of NAACL-HLT 2021}, pages 5835--5847, 2021.

\bibitem[{Qwen Team}(2025)]{qwen-2025-reranker}
{Qwen Team}.
\newblock {Qwen3-Reranker-0.6B}, 2025.
\newblock Model card, \url{https://huggingface.co/Qwen/Qwen3-Reranker-0.6B}.

\bibitem[{Qwen Team}(2026)]{qwen-2026-qwen4}
{Qwen Team}.
\newblock {Qwen4-35B-A3B}, 2026.
\newblock Model card, \url{https://huggingface.co/Qwen/Qwen4-35B-A3B}.

\bibitem[Reimers and Gurevych(2019)]{reimers-gurevych-2019-sbert}
Nils Reimers and Iryna Gurevych.
\newblock Sentence-{BERT}: Sentence embeddings using {S}iamese {BERT}-networks.
\newblock In \emph{Proceedings of the 2019 Conference on Empirical Methods in
  Natural Language Processing and the 9th International Joint Conference on
  Natural Language Processing ({EMNLP-IJCNLP})}, pages 3982--3992, Hong Kong,
  China, November 2019. Association for Computational Linguistics.
\newblock \doi{10.18653/v1/D19-1410}.
\newblock URL \url{https://aclanthology.org/D19-1410/}.

\bibitem[Reimers and Gurevych(2020)]{reimers-gurevych-2020-multilingual}
Nils Reimers and Iryna Gurevych.
\newblock Making monolingual sentence embeddings multilingual using knowledge
  distillation.
\newblock In \emph{Proceedings of EMNLP 2020}, pages 4512--4525, 2020.

\bibitem[Santhanam et~al.(2022)Santhanam, Khattab, Saad-Falcon, Potts, and
  Zaharia]{santhanam-etal-2022-colbertv2}
Keshav Santhanam, Omar Khattab, Jon Saad-Falcon, Christopher Potts, and Matei
  Zaharia.
\newblock {ColBERTv2}: Effective and efficient retrieval via lightweight late
  interaction.
\newblock In \emph{Proceedings of NAACL-HLT 2022}, pages 3715--3734, 2022.

\bibitem[Schechter~Vera et~al.(2025)Schechter~Vera, Dua, Zhang, Salz, Mullins,
  Raghuram~Panyam, Smoot, Naim, Zou, Chen, Cer,
  et~al.]{google-2024-embeddinggemma}
Henrique Schechter~Vera, Sahil Dua, Biao Zhang, Daniel Salz, Ryan Mullins,
  Sindhu Raghuram~Panyam, Sara Smoot, Iftekhar Naim, Joe Zou, Feiyang Chen,
  Daniel Cer, et~al.
\newblock {EmbeddingGemma}: Powerful and lightweight text representations.
\newblock arXiv:2509.20354, 2025.

\bibitem[Shazeer et~al.(2017)Shazeer, Mirhoseini, Maziarz, Davis, Le, Hinton,
  and Dean]{shazeer-etal-2017-moe}
Noam Shazeer, Azalia Mirhoseini, Krzysztof Maziarz, Andy Davis, Quoc Le,
  Geoffrey Hinton, and Jeff Dean.
\newblock Outrageously large neural networks: The sparsely-gated
  mixture-of-experts layer.
\newblock In \emph{International Conference on Learning Representations}, 2017.

\bibitem[Souza et~al.(2020)Souza, Nogueira, and
  Lotufo]{souza-etal-2020-bertimbau}
F{\'a}bio Souza, Rodrigo Nogueira, and Roberto Lotufo.
\newblock {BERT}imbau: Pretrained {BERT} models for {B}razilian {P}ortuguese.
\newblock In \emph{Proceedings of the 9th Brazilian Conference on Intelligent
  Systems (BRACIS 2020)}, volume 12319 of \emph{Lecture Notes in Computer
  Science (LNAI)}, pages 403--417. Springer, 2020.
\newblock \doi{10.1007/978-3-030-61377-8_28}.

\bibitem[Stekel(2026{\natexlab{a}})]{dozero-2026-code}
Tardelli Ronan~Coelho Stekel.
\newblock {DoZero}: code, models and data, 2026{\natexlab{a}}.
\newblock \url{https://github.com/tardellirs/dozero-embed}.

\bibitem[Stekel(2026{\natexlab{b}})]{stekel-2026-mtebbr}
Tardelli Ronan~Coelho Stekel.
\newblock {MTEB-BR}: A text embedding benchmark for {B}razilian {P}ortuguese.
\newblock arXiv:2607.04581, 2026{\natexlab{b}}.

\bibitem[Su et~al.(2021)Su, Lu, Pan, Murtadha, Wen, and
  Liu]{su-etal-2021-roformer}
Jianlin Su, Yu~Lu, Shengfeng Pan, Ahmed Murtadha, Bo~Wen, and Yunfeng Liu.
\newblock {RoFormer}: Enhanced transformer with rotary position embedding.
\newblock arXiv:2104.09864, 2021.

\bibitem[Svenstrup et~al.(2017)Svenstrup, Hansen, and
  Winther]{svenstrup-etal-2017-hash}
Dan Svenstrup, Jonas~Meinertz Hansen, and Ole Winther.
\newblock Hash embeddings for efficient word representations.
\newblock In \emph{Advances in Neural Information Processing Systems 30}, 2017.

\bibitem[Tulkens and van Dongen(2024)]{tulkens-vandongen-2024-model2vec}
St{\'e}phan Tulkens and Thomas van Dongen.
\newblock {Model2Vec}: Fast state-of-the-art static embeddings, 2024.
\newblock Software, \url{https://github.com/MinishLab/model2vec}.

\bibitem[{VAGO Solutions}(2026)]{vago-2025-moedernbert}
{VAGO Solutions}.
\newblock {SauerkrautLM-MoEdernColBERT}: mixture-of-experts {ColBERT} models
  (1.5m, 27m and 115m), 2026.
\newblock Hugging Face model cards,
  \url{https://huggingface.co/VAGOsolutions/SauerkrautLM-MoEdernColBERT-1.5M}.

\bibitem[Wang et~al.(2024)Wang, Yang, Huang, Yang, Majumder, and
  Wei]{wang-etal-2024-e5}
Liang Wang, Nan Yang, Xiaolong Huang, Linjun Yang, Rangan Majumder, and Furu
  Wei.
\newblock Multilingual {E5} text embeddings: A technical report.
\newblock arXiv:2402.05672, 2024.

\bibitem[Wang et~al.(2020)Wang, Wei, Dong, Bao, Yang, and
  Zhou]{wang-etal-2020-minilm}
Wenhui Wang, Furu Wei, Li~Dong, Hangbo Bao, Nan Yang, and Ming Zhou.
\newblock {MiniLM}: Deep self-attention distillation for task-agnostic
  compression of pre-trained transformers.
\newblock In \emph{Advances in Neural Information Processing Systems 33}, 2020.

\bibitem[Warner et~al.(2024)Warner, Chaffin, Clavi{\'e}, Weller, Hallstr{\"o}m,
  Taghadouini, Gallagher, Biswas, Ladhak, Aarsen, Cooper, Adams, Howard, and
  Poli]{warner-etal-2024-modernbert}
Benjamin Warner, Antoine Chaffin, Benjamin Clavi{\'e}, Orion Weller, Oskar
  Hallstr{\"o}m, Said Taghadouini, Alexis Gallagher, Raja Biswas, Faisal
  Ladhak, Tom Aarsen, Nathan Cooper, Griffin Adams, Jeremy Howard, and Iacopo
  Poli.
\newblock Smarter, better, faster, longer: A modern bidirectional encoder for
  fast, memory efficient, and long context finetuning and inference.
\newblock arXiv:2412.13663, 2024.

\bibitem[Xiong et~al.(2021)Xiong, Xiong, Li, Tang, Liu, Bennett, Ahmed, and
  Overwijk]{xiong-etal-2021-ance}
Lee Xiong, Chenyan Xiong, Ye~Li, Kwok-Fung Tang, Jialin Liu, Paul~N. Bennett,
  Junaid Ahmed, and Arnold Overwijk.
\newblock Approximate nearest neighbor negative contrastive learning for dense
  text retrieval.
\newblock In \emph{International Conference on Learning Representations}, 2021.

\bibitem[Zhang et~al.(2025)Zhang, Li, Long, Zhang, Lin, Yang, Xie, Yang, Liu,
  Lin, Huang, and Zhou]{qwen3-team-2024-qwen3}
Yanzhao Zhang, Mingxin Li, Dingkun Long, Xin Zhang, Huan Lin, Baosong Yang,
  Pengjun Xie, An~Yang, Dayiheng Liu, Junyang Lin, Fei Huang, and Jingren Zhou.
\newblock {Q}wen3 embedding: Advancing text embedding and reranking through
  foundation models.
\newblock arXiv:2506.05176, 2025.

\bibitem[Zhang et~al.(2026)Zhang, Liao, Yu, Di, and Wang]{f2llm-2025}
Ziyin Zhang, Zihan Liao, Hang Yu, Peng Di, and Rui Wang.
\newblock {F2LLM-v2}: Inclusive, performant, and efficient embeddings for a
  multilingual world.
\newblock arXiv:2603.19223, 2026.

\end{thebibliography}

\appendix
\section{Development History on the 1.5M Model}
\label{app:exploration}

Before training from scratch, we explored the recipe on a pretrained 1.5M ColBERT (SauerkrautLM-MoEdernColBERT-1.5M with its original tokenizer), evaluating every run on MTEB-BR as a single vector.
Table~\ref{tab:history} lists the runs that shaped the final recipe.

\begin{table}[h]
\centering
\caption{Selected runs of the early exploration (single vector, MTEB-BR macro). These runs set the base hyperparameters and were evaluated on MTEB-BR.}
\label{tab:history}
\small
\begin{tabular}{llr}
\toprule
Run & Change & Macro \\
\midrule
A  & no training, mean of backbone states & 35.95 \\
E1 & distillation only, 512 steps & 37.61 \\
E2 & + MNRL 0.3 on 117k pairs & 40.38 \\
E3 & + 300k texts, 3 epochs & 41.11 \\
E7 & 10 epochs & 42.09 \\
E10 & E3 + 200k short sentences & 41.83 \\
E11 & short sentences + 6 epochs & 42.59 \\
P1 & 18 epochs in total, relational weight 4.0 & 44.35 \\
P4 & Portuguese tokenizer, 16k Unigram, $k=32$ (6 epochs) & 43.71 \\
FP & Portuguese tokenizer, 800k texts, accent augmentation & 44.80 \\
Z0 & same recipe from random weights (12 epochs) & 44.58 \\
\bottomrule
\end{tabular}
\end{table}

Distillation alone first lowered STS and pair classification; MNRL on real pairs recovered STS by 5.9 points, and adding short sentences to the distillation set improved pair classification by 0.7.
Using a projection to the teacher's 4096 dimensions at inference was worse than the native output, and a separate contrastive stage after distillation did not help.
A Portuguese 16k tokenizer helped exactly where the original multilingual tokenizer failed (tax, audit and scientific vocabulary) but first lost on general search; with more training and the larger corpus it reached the original tokenizer (44.80 against 44.64, within noise and with slightly different loss settings).
Among Portuguese tokenizers, a 16k vocabulary with $k=32$ beat a 30k vocabulary at the same parameter count (43.71 against 42.91).
Finally, the same recipe from random weights (Z0) matched the pretrained start, which led to the from-scratch \dz{} models.

\end{document}